\documentclass[10pt,twocolumn,letterpaper]{article}
\usepackage[pagenumbers]{cvpr}
\usepackage[T1]{fontenc}
\usepackage{times}
\usepackage{graphicx}
\usepackage{amsmath,amssymb}
\usepackage{booktabs,tabularx,array}
\usepackage{algorithm}
\usepackage{algpseudocode}
\usepackage{microtype}
\usepackage{xspace}
\ifdefined\pdfminorversion
\else
  \AtBeginDocument{}
\fi
\newcommand{\method}{Reference Forcing\xspace}

\newcommand{\soft}{\mathrm{soft}}

\newcommand{\figref}[1]{Fig.~\ref{#1}}
\newcommand{\tabref}[1]{Table~\ref{#1}}
\definecolor{rfblue}{HTML}{4477AA}
\definecolor{rfteal}{HTML}{228877}
\definecolor{rforange}{HTML}{CC8833}
\definecolor{rfgray}{HTML}{687481}

\definecolor{cvprblue}{rgb}{0.21,0.49,0.74}
\usepackage[pagebackref,breaklinks,colorlinks,allcolors=cvprblue]{hyperref}
\newcommand{\RFAuthor}[2]{#1\texorpdfstring{\textsuperscript{#2}}{}}
\newcommand{\RFAuthors}{%
  \RFAuthor{Minghao Yang}{1,2,\ensuremath{\ddagger}}, \RFAuthor{Zechen Bai}{3}, \RFAuthor{Hao Jiang}{2},
  \RFAuthor{Guorui Song}{1}, \RFAuthor{Kangjie Chen}{1}, \RFAuthor{Dake Zhong}{1},%
  \texorpdfstring{\\}{ }%
  \RFAuthor{Luyuan Zhang}{1}, \RFAuthor{Feice Huang}{1}, \RFAuthor{Zihan Gao}{1},
  \RFAuthor{Guoxin Zhang}{2}, \RFAuthor{Alex Jinpeng Wang}{4,\ensuremath{\dagger}},
  \RFAuthor{Haoqian Wang}{1,\ensuremath{\dagger}}%
}
\newcommand{\RFAffiliations}{%
  \textsuperscript{1}Tsinghua University\quad
  \textsuperscript{2}KlingAI Research\quad
  \textsuperscript{3}National University of Singapore\quad
  \textsuperscript{4}Central South University%
}
\newcommand{\RFAuthorNotes}{%
  \textsuperscript{\ensuremath{\ddagger}}This work was conducted during the author's internship at KlingAI.\quad
  \textsuperscript{\ensuremath{\dagger}}Corresponding authors.%
}

\hypersetup{pdfpagelayout=OneColumn,
  pdftitle={Reference Forcing: Multi-Round Interactive Streaming Video Generation with Visual References},
  pdfauthor={\RFAuthors}}
\title{Reference Forcing: Multi-Round Interactive Streaming\\Video Generation with Visual References}
\author{\RFAuthors\\{\small\RFAffiliations}\\{\footnotesize\RFAuthorNotes}}
\makeatletter
\patchcmd{\@maketitle}{\vskip .375in}{\vskip .035in}{}{\errmessage{Title top spacing patch failed}}
\patchcmd{\@maketitle}{\vspace*{24pt}}{\vspace*{12pt}}{}{\errmessage{Title author spacing patch failed}}
\patchcmd{\@maketitle}{\begin{tabular}[t]{c}}{\begin{tabular}[t]{@{}c@{}}}{}{\errmessage{Author table spacing patch failed}}
\AddToHook{cmd/@maketitle/after}{\vspace{-14pt}\par\noindent
\begin{minipage}{\textwidth}
  \centering
  \includegraphics[width=\textwidth]{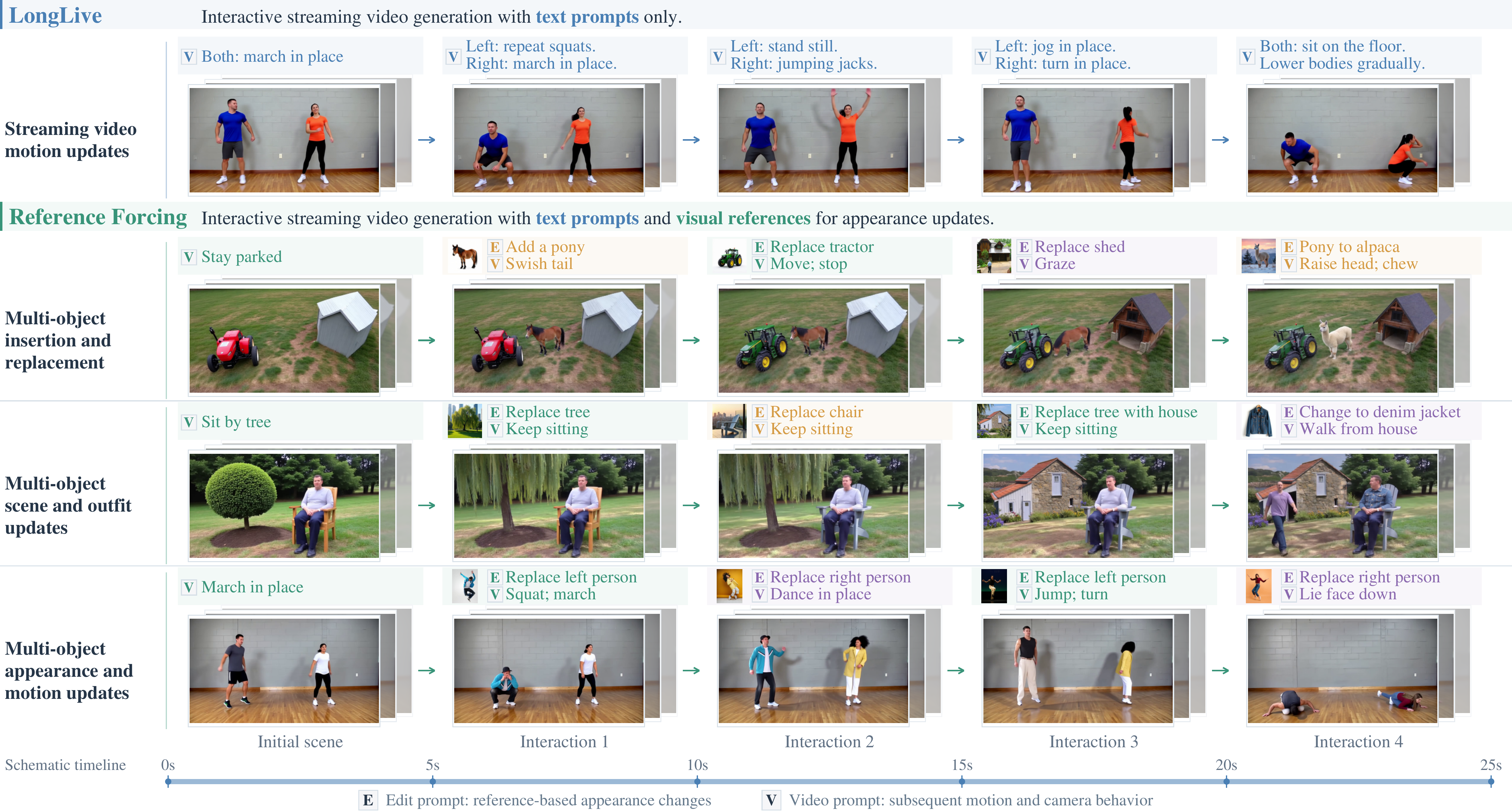}
  \captionof{figure}{\textbf{Multi-round reference interaction in streaming video.} Unlike streaming video generation with text-only interaction, \method also uses visual references to guide object appearance changes in streaming video.}
  \label{fig:teaser}
\end{minipage}
\par\smallskip
}
\makeatother
\begin{document}
\maketitle
\begingroup
\patchcmd{\abstract}{\vspace*{12pt}}{\vspace*{0pt}}{}{\errmessage{Abstract spacing patch failed}}
\begin{abstract}
Visual references provide a natural medium for interactive video generation: a user specifies an object's identity through a reference image, and its subsequent behavior through text. However, integrating these inputs into streaming generation raises two challenges. First, recent history carries the old object's appearance and motion, which can conflict with the new reference and requested motion. Second, across repeated interactions, newly introduced objects must remain faithful to their references while unchanged objects retain identities established earlier. We present \method, a framework for reference guided streaming video generation that combines two complementary components without any training. Our first component, \textbf{reference recache with local refine}, incorporates a reference guided image edit into the conditioning cache and attenuates subsequent reads from changed regions of local history, reducing reliance on potentially conflicting visual context. The second, \textbf{reference sink as memory}, retains edited chunks as reference sinks, with per-object versions and spatial read weights. It updates the validity of stored object states after each interaction, suppressing superseded regions while preserving evidence for unchanged objects. To better evaluate reference guided interactive streaming video generation, we also introduce \mbox{\textbf{ReferenceStreaming320}}, a benchmark of 320 scripts and 960 non-reused reference assets spanning four interaction tasks, with object-specific reference lifetimes for evaluating repeated updates and preservation of unchanged objects. Experiments demonstrate that \method outperforms competing methods in reference fidelity, interaction success, and overall video quality. These gains include stronger motion adherence and better preservation of unchanged objects across repeated interactions.
See the \href{https://susuymh.github.io/reference-forcing/}{project page} for video examples.
\vspace{-12pt}
\end{abstract}
\endgroup

\section{Introduction}
Video diffusion models can generate short clips with detailed scenes, diverse subjects, and coherent motion from text and images~\cite{kong2024hunyuan,wan2025}. Most video generation interfaces ask users to provide these inputs before generation begins. In applications such as live storyboarding and scene exploration, users may decide what should happen next after seeing how the scene develops.

Streaming generation supports this workflow by producing video incrementally. Autoregressive diffusion models condition each new chunk on a compact history~\cite{chen2024diffusionforcing,huang2025selfforcing}, and methods such as LongLive let users steer what happens next by updating the text prompt during generation~\cite{yang2025longlive,zhu2026causalforcing}. When users want to introduce or replace an object, text alone can leave the intended appearance open to interpretation. A reference image lets users specify the desired identity and appearance directly, and a video prompt guides the object's subsequent motions (\figref{fig:teaser}).

\begin{figure}[t]
  \centering
  \includegraphics[width=\linewidth]{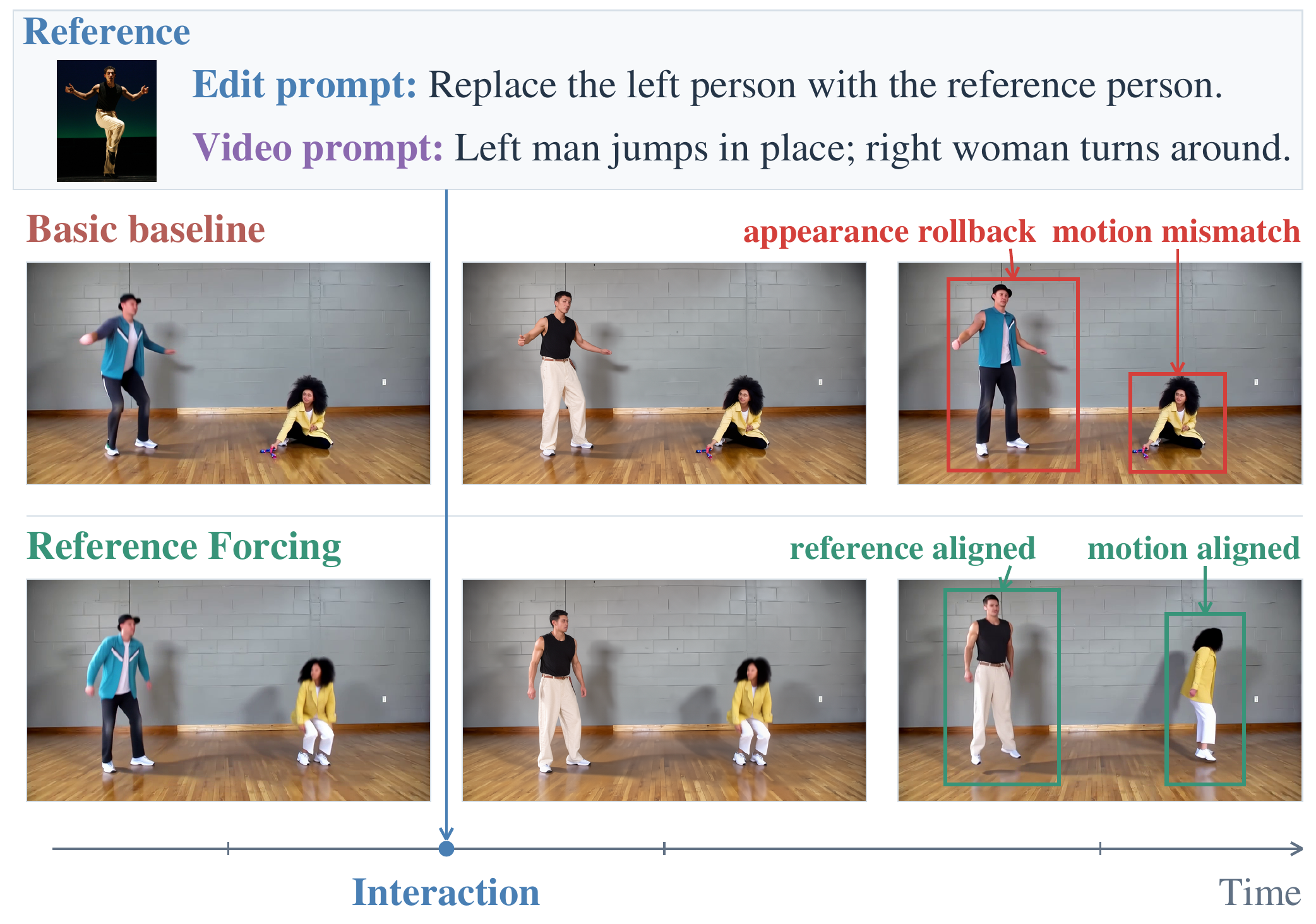}
\caption{Reference Forcing better preserves reference appearance and follows motion instructions after interactive edits.}
  \label{fig:motivation}
\end{figure}

However, introducing visual references into an ongoing video stream raises two challenges. First, the generator relies on recent frames for a coherent continuation. At the time of an edit, those frames still depict the target object's previous appearance and motion. Conditioning on this history can cause the object to revert to its former appearance or continue its previous motion despite the new reference and video prompt (\figref{fig:motivation}). Second, visual memory from earlier interactions can contain outdated appearances of edited objects alongside useful cues for other objects. As edits accumulate, the generator must preserve cues that reflect each object's current appearance and suppress those associated with superseded versions.

We introduce \method, a training-free framework that integrates new visual references into the generator's conditioning history and controls which historical cues guide subsequent frames. At each interaction, \textbf{reference recache with local refine} incorporates the reference-guided edit into the local conditioning history under the updated video prompt. A spatial attention prior then modulates how the generator reads this history, limiting the influence of pre-edit cues in the affected regions while retaining the surrounding context for coherent continuation. Across interactions, \textbf{reference sink as memory} preserves edited contexts as persistent visual anchors and records the object versions they depict. After each edit, these versions guide how the generator attends to stored context, allowing it to reuse cues for current object appearances and suppress cues from superseded states within the same memory.

To evaluate multi-round reference control, we introduce ReferenceStreaming320, a benchmark of scripted object introductions and replacements during streaming generation. Each script specifies when each reference arrives and which object it targets. A reference remains valid until its target object is updated again, allowing us to assess whether each edit produces the requested appearance and whether previously established appearances persist through later edits to other objects.

Our contributions are threefold:
\begingroup
\renewcommand{\labelitemi}{$\bullet$}
\begin{itemize}
  \item \textbf{Method:} We introduce \textit{Reference Forcing}, a training-free framework that updates local conditioning when a new reference arrives and tracks which object appearances remain valid in memory across edits.
  \item \textbf{Benchmark:} \textit{ReferenceStreaming320} comprises 320 scripts and 960 distinct reference images across four interaction tasks.
  \item \textbf{Empirical findings:} Ablations show that local refinement improves adherence to updated motion prompts and that state-aware memory helps preserve previously established object appearances across edits.
\end{itemize}
\endgroup

\section{Related Work}
\paragraph{Video generation and streaming.}
Large-scale video diffusion models provide strong visual priors~\cite{kong2024hunyuan,wan2025}. Diffusion Forcing combines autoregressive prediction with diffusion, and Self Forcing addresses the training--inference gap in autoregressive video generation~\cite{chen2024diffusionforcing,huang2025selfforcing}. LongLive and Causal Forcing enable efficient interactive streaming generation~\cite{yang2025longlive,zhu2026causalforcing}. Rolling Forcing and related approaches further advance the efficiency, long-horizon consistency, and controllability of streaming video generation~\cite{ICLR2026_935151cc,Yin_2025_CVPR,Henschel_2025_CVPR,chen2025skyreelsv2infinitelengthfilmgenerative,ai2025magi1autoregressivevideogeneration,ICLR2026_8a30aba6,ICLR2026_0cece806}. We build on this line of work to support visual reference updates at inference time.

\paragraph{Interactive visual references.}
Vidu S2 supports interactive visual control through dedicated training~\cite{zhang2026vidus2}. Custom Forcing uses persistent visual anchors for training-free subject customization~\cite{ok2026customforcing}, and ReferStream introduces new subjects into an ongoing stream through temporary reference injection~\cite{xu2026referstream}. \method uses a frozen generator to support repeated replacements of objects already in the scene. Users can change an object's identity or shape over successive edits while retaining the appearances previously specified for other objects.

\paragraph{Memory and state consistency.}
MemFlow retrieves historical frames relevant to the current prompt~\cite{ji2025memflow}. IAMFlow tracks persistent entities and verifies their attributes across prompt changes~\cite{liu2026iamflow}. \method tracks which appearance is current for each object after a replacement. This lets the generator reuse visual evidence for one object from a stored scene that also depicts an outdated appearance of another.

\section{Method}
\label{sec:method}
\paragraph{Overview.}
We first outline the streaming backbone and interaction inputs (Sec.~\ref{sec:streaming}). Next, reference recache with local refine incorporates each edit and controls how subsequent frames read local history (Sec.~\ref{sec:local}). Finally, state-aware reference memory preserves valid object cues and suppresses superseded appearances across interactions (Sec.~\ref{sec:memory}).

\begin{figure*}[t]
  \centering
  \includegraphics[width=\textwidth]{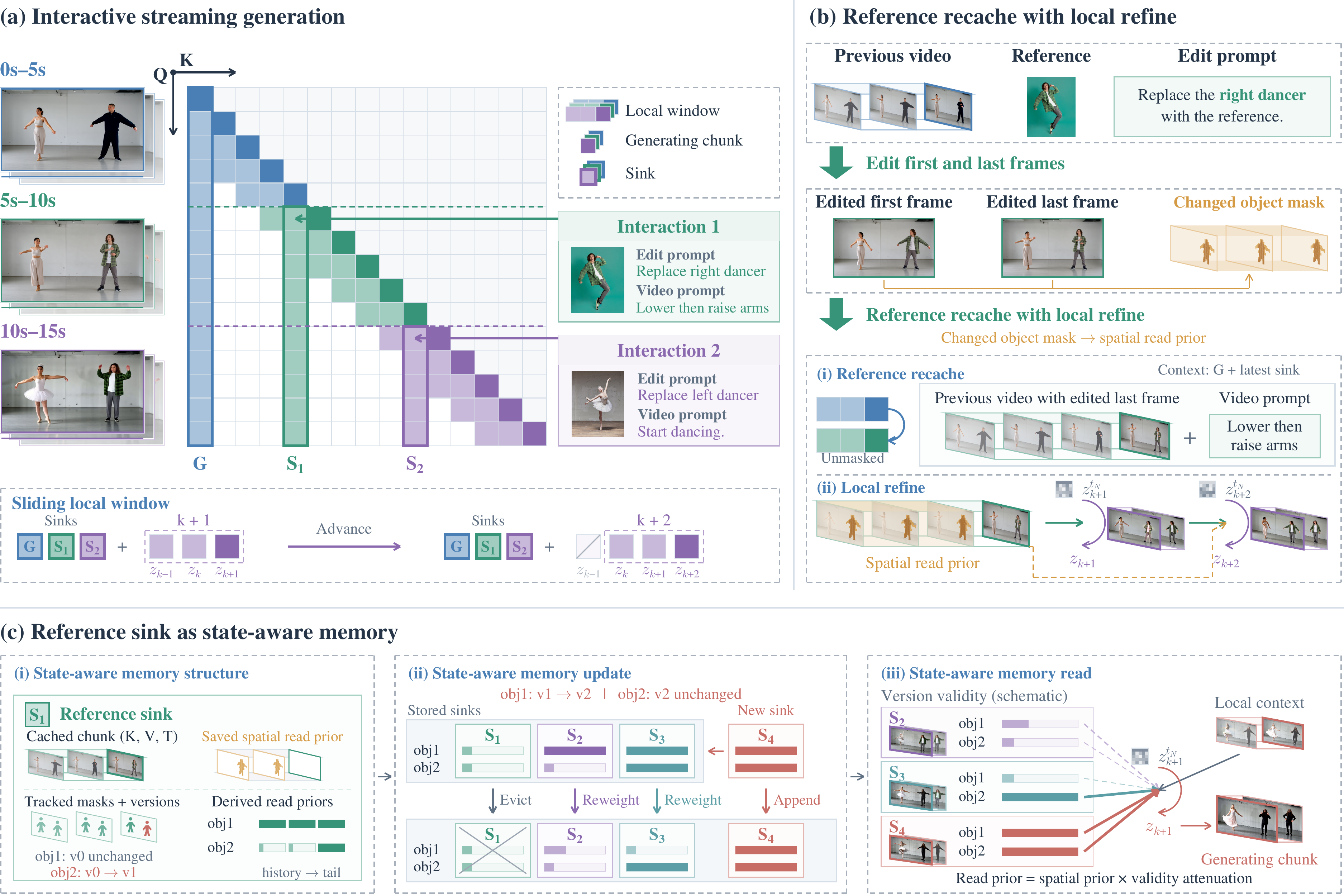}
  \caption{\textbf{Reference Forcing.} (a) Each interaction supplies a reference image with edit prompt and video prompt. New generating chunks attend to the sliding window, fixed global sink, and reference sinks. (b) Recaching rebuilds local KV with the edited tail and video prompt. A spatial prior from both endpoint edits downweights later reads of changed regions. (c) Object versions guide reads from older sinks, suppressing outdated regions while retaining valid cues in the same chunk. Times, prompts, and versions are schematic.}
  \label{fig:overview}
\end{figure*}

\subsection{Streaming Video Generation}
\label{sec:streaming}
We use a frozen autoregressive video diffusion model that generates latent chunks $z_1,\ldots,z_K$ conditioned on past chunks and the active video prompt $p_k$:
\begin{equation}
 p_\theta(z_{1:K}\mid p_{1:K})
 =\prod_{k=1}^{K}p_\theta(z_k\mid z_{<k},p_k).
 \label{eq:ar}
\end{equation}
Each chunk starts from Gaussian noise $z_k^{t_N}$ and follows the backbone's denoising updates,
\begin{equation}
 z_k^{t_{n-1}}
 =\mathcal D_\theta(z_k^{t_n},t_n,t_{n-1};\mathcal C_k,p_k),
 \label{eq:diffusion}
\end{equation}
for $n=N,\ldots,1$ and $t_N>\cdots>t_0=0$. Here $\mathcal D_\theta$ is one sampler update and $\mathcal C_k$ contains the available visual keys and values (KV).

Following LongLive~\cite{yang2025longlive}, a sliding \emph{local window} evicts its oldest ordinary chunk to make room for generation. The retained history, or \emph{previous video}, is $\mathcal V^{\mathrm{prev}}=(I_1,\ldots,I_T)$. Its KV provide recent temporal context.

In \figref{fig:overview}(a), $G$ stores the initial global context and $S_1,S_2,\ldots$ are reference sinks. The fixed-global configuration keeps $G$ unchanged and readable, outside the local window and reference memory bank.

Interaction $e$ supplies a reference $r_e$, an edit prompt $p_e^{\mathrm{edit}}$ specifying the visual change, and a video prompt $p_e^{\mathrm{video}}$ specifying subsequent scene and motion. Our method updates the conditioning without changing model weights.

\subsection{Reference recache with local refine}
\label{sec:local}
\paragraph{Reference recache.}
A frozen image editor $\mathcal E$ edits both endpoints of the previous video:
\begin{equation}
 I_s^+=\mathcal E(I_s,r_e,p_e^{\mathrm{edit}}),
 \qquad s\in\{1,T\},
 \label{eq:edit}
\end{equation}
Before/after RGB differences define two change regions. Their union supports a soft \emph{changed object mask} $M_e$, with higher confidence in the intersection. We use this mask in fixed image coordinates, without estimating an intervening trajectory.

We encode the edited tail with the causal VAE and replace only its temporal latent, yielding $\mathcal V^{\mathrm{prev},+}$; other history latents are unchanged. The first-frame edit supplies mask evidence only. We then rebuild KV under the new video prompt:
\begin{equation}
 \mathcal C_e^+
 =\operatorname{Recache}_\theta
   (\mathcal V^{\mathrm{prev},+},p_e^{\mathrm{video}};\mathcal H_e).
 \label{eq:recache}
\end{equation}
Here $\mathcal H_e$ is the existing recache context: $G$ and the most recent reference sink, when available and enabled. Recache runs at $t=0$, with causal attention across chunks and bidirectional attention within each chunk. It applies no spatial read prior; memory and read priors are updated afterward.

\paragraph{Local refine.}
Unedited history still carries the old appearance and motion, which can compete with the new reference and motion. Local refine attenuates these affected regions during subsequent reads.

We map $M_e$ to priors $W_e^{\soft}=\Phi(M_e)$, assigning each historical key $k_j$ a weight $w_j^{\soft}\in(0,1]$. Confident changes receive stronger attenuation than uncertain boundaries; the edited anchor and unmasked regions retain weight $1$. Local and memory reads share weighted attention:
\begin{equation}
 a_{ij}=
 \frac{w_j\exp(q_i^\top k_j/\sqrt d)}
 {\sum_{u\in\mathcal S}w_u\exp(q_i^\top k_u/\sqrt d)},
 \label{eq:attn}
\end{equation}
where $q_i$ is a query, $d$ the key dimension, $\mathcal S$ the available visual keys, and $w_j\in[0,1]$ a query-shared key prior. Local refine sets $w_j=w_j^{\soft}$; memory can further suppress keys (Sec.~\ref{sec:memory}). Each prior scales an unnormalized attention score; zero weights exclude keys.

The same spatial prior covers unedited historical positions during denoising and subsequent clean-cache updates. Newly generated keys are unattenuated. Ordinary history leaves the window as generation advances; stored reference sinks retain their priors.

\subsection{Reference sink as state-aware memory}
\label{sec:memory}
A stored scene can contain both superseded versions of an edited object and valid evidence for unchanged objects. State-aware memory distinguishes these regions to preserve object consistency across repeated updates.

\paragraph{State-aware memory structure.}
After recache, we store the final historical chunk as a \emph{reference sink}:
\begin{equation}
 \mathcal S_e=
 (K_e,V_e,\mathcal T_e,W_e^{\soft},\mathcal O_e),
 \label{eq:memory_structure}
\end{equation}
Here $K_e,V_e$ cover the complete chunk, $\mathcal T_e$ records original temporal positions, $W_e^{\soft}$ contains the chunk's saved priors, and $\mathcal O_e$ associates object IDs with masks and versions at each position. The edited endpoint anchors the new state; earlier positions may still depict its previous version. KV are stored by chunk, with object annotations controlling spatial reads.

SAM segments the first generated image and edited endpoints~\cite{ravi2024sam2}; CoTracker3 propagates object locations through generated intervals~\cite{karaev2024cotracker3}. Stored masks use each sink's historical coordinates. Unlike the shared changed-region prior, these masks identify individual objects, whose logical IDs persist across versions.

\paragraph{State-aware memory update.}
A bank of capacity $L$ appends the new sink and evicts the oldest when full:
\begin{equation}
 \mathcal M_e=\operatorname{Tail}_{L}
   \bigl(\mathcal M_{e-1}\mathbin{\Vert}[\mathcal S_e]\bigr),
 \label{eq:memory_update}
\end{equation}
where $\Vert$ concatenates entries and $\operatorname{Tail}_{L}$ keeps the latest $L$. Confirmed target association and observed visual change advance the edited object's version; other versions remain unchanged. This detects an update, not its reference fidelity. Tracking restarts at the edited endpoint. Read priors are refreshed after interactions without modifying retained KV or repeatedly decaying weights during generation.

\paragraph{State-aware memory read.}
Let $v_e(o)$ be object $o$'s current version, and $\nu_{j,o},m_{j,o}$ its stored version and soft-mask support at token $j$. Superseded and valid supports are
\begin{equation}
 \begin{aligned}
  s_j&=\max_o m_{j,o}\,\mathrm I[\nu_{j,o}<v_e(o)],\\
  h_j&=\max_o m_{j,o}\,\mathrm I[\nu_{j,o}\geq v_e(o)],
 \end{aligned}
 \label{eq:memory_validity}
\end{equation}
where $\mathrm I[\cdot]$ is an indicator. For older sinks, we combine validity with the saved spatial prior:
\begin{equation}
 \begin{aligned}
  u_j&=s_j(1-h_j),\\
  w_j&=\mathcal Q\!\left(w_j^{\soft}\,g(u_j)\right),
 \end{aligned}
 \label{eq:memory}
\end{equation}
Here $g$ is a nonincreasing validity attenuation and $\mathcal Q$ discretizes positive priors while preserving zeros. The factor $1-h_j$ protects overlap with valid objects: confident obsolete regions are excluded, uncertain ones attenuated. The newest sink uses $w_j=w_j^{\soft}$, with weight $1$ at its edited endpoint; version suppression applies at later interactions.

Global, local, and memory keys use Eq.~\eqref{eq:attn} during denoising and clean-cache updates. Overlapping local/memory positions appear once, using the memory prior and original temporal position. Enabled global and otherwise unweighted keys retain weight $1$.

\section{ReferenceStreaming320 Benchmark}
\label{sec:benchmark}

\begin{figure}[t]
 \centering
 \includegraphics[width=\linewidth]{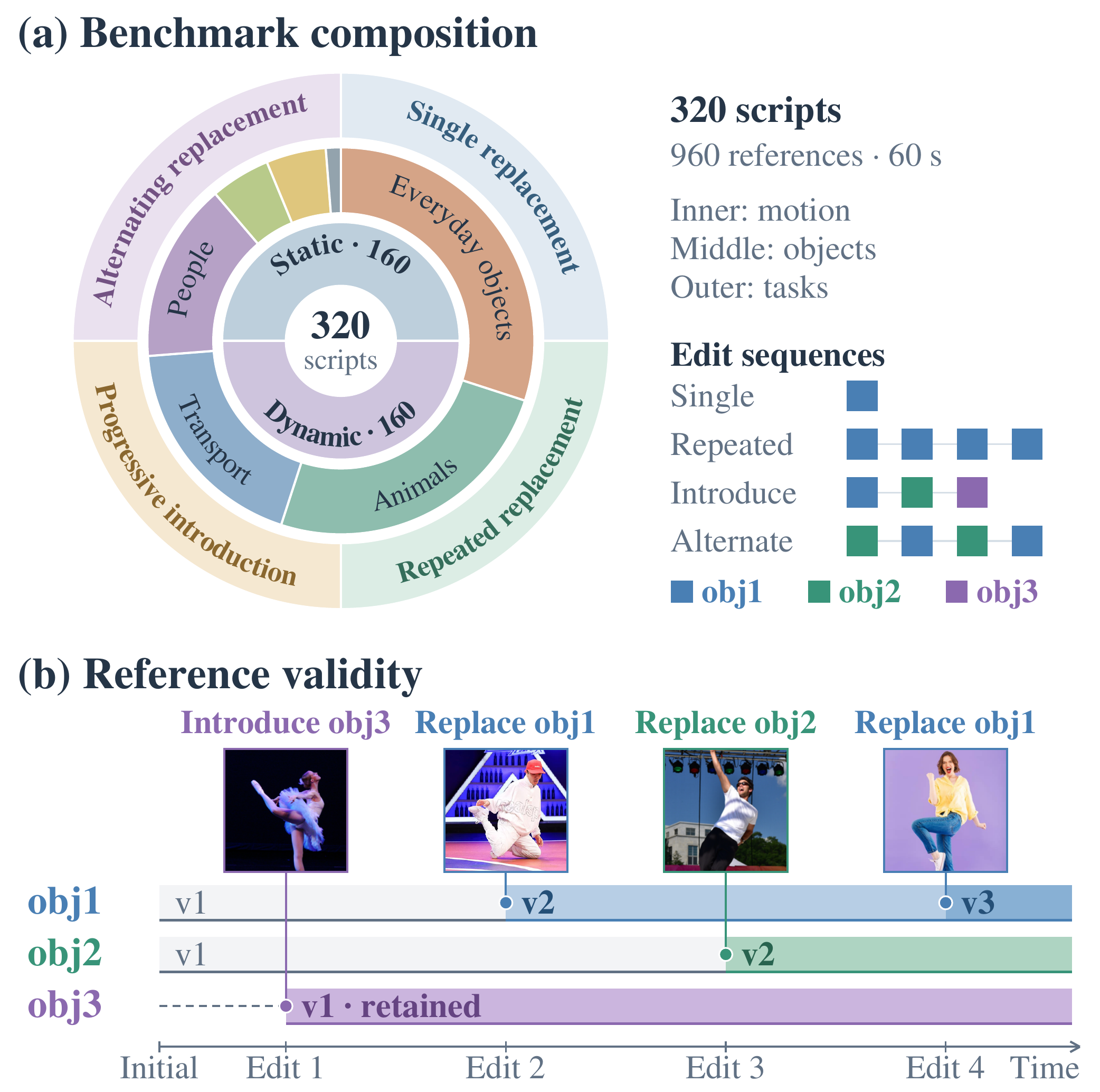}
 \caption{\textbf{\mbox{ReferenceStreaming320}.} (a) Independent motion, object, and task distributions (inner to outer), with schematic edit sequences. Static/dynamic denote low/high subject motion. (b) Four reference interactions. Gray denotes initial appearance; colors identify objects. Dashed lines indicate absence. References remain valid until the same object is replaced.}
 \label{fig:benchmark_compact}
\end{figure}

\mbox{ReferenceStreaming320} evaluates whether a generator adopts the requested appearance, maintains it during motion, and preserves the established appearances of other objects through later edits (\figref{fig:benchmark_compact}).

\vspace{-6pt}
\paragraph{Task taxonomy and event schedules.}
The benchmark contains 320 scripts of 60 seconds each, with 80 per task: \emph{single-object, single replacement} replaces one existing object once; \emph{single-object, repeated replacement} replaces the same object four times; \emph{multiple-object, progressive introduction} adds three objects, one per event, to an initially empty target scene; and \emph{multiple-object, alternating replacement} updates two existing objects in turn over four events. Detailed schedules and event totals are provided in the supplementary.

\vspace{-6pt}
\paragraph{Diverse, non-reused reference assets.}
Eighty scene profiles are reused across the four tasks, with a distinct reference image for every event. References come from Subjects200K~\cite{Tan_2025_ICCV}, HumanArt~\cite{Ju_2023_CVPR}, Unsplash-Turbo, COCO~\cite{lin2014coco}, and ImageNet~\cite{deng2009imagenet}. Replacements include changes in object identity and shape.

\paragraph{Camera control and physically compatible prompts.}
Each task includes 40 low-motion and 40 high-motion scripts. Continuous-shot framing is designed to keep objects visible. Edit prompts specify appearance updates, while video prompts specify subsequent motion compatible with the updated object.

\begin{table*}[t]
 \centering
 \caption{\textbf{Comparison on \mbox{ReferenceStreaming320}.} Bidirectional models use sequential-clip adapters; streaming models extend cached history. Metric groups measure reference/text similarity, judged task success, and video quality/alignment. See the supplementary for metric definitions and formulas.}
 \label{tab:main}
 \footnotesize
 \setlength{\tabcolsep}{1.3pt}
\begin{tabular*}{\textwidth}{@{\extracolsep{\fill}}lccccccccccccc@{}}
\toprule
 & & \multicolumn{3}{c}{Similarity $\uparrow$} & \multicolumn{5}{c}{Judge score (\%) $\uparrow$} & \multicolumn{4}{c}{Quality / alignment $\uparrow$} \\
\cmidrule(lr){3-5}\cmidrule(l){6-10}\cmidrule(l){11-14}
Method & Steps & DINO & Ref. GME & Text GME & Identity & Intro. & Hold & Motion & Count & Quality & Consistency & CLIPScore & Aesthetic \\
\midrule
\multicolumn{14}{@{}l@{}}{\textit{Bidirectional reference models}} \\
Phantom~\cite{liu2025phantom} & 50 & 0.395 & 0.594 & 0.575 & 14.4 & 25.0 & 15.1 & 41.5 & 41.5 & 0.778 & 0.913 & 26.6 & 0.512 \\
VACE~\cite{jiang2025vace} & 50 & 0.496 & 0.699 & \textbf{0.629} & 43.5 & 54.8 & 42.0 & 85.6 & 85.7 & 0.812 & \textbf{0.950} & 28.2 & 0.538 \\
\midrule
\multicolumn{14}{@{}l@{}}{\textit{Autoregressive streaming models}} \\
MemFlow~\cite{ji2025memflow} & 4 & 0.381 & 0.629 & 0.598 & 25.1 & 55.5 & 23.8 & 74.2 & 74.5 & 0.812 & 0.927 & 28.1 & 0.546 \\
IAMFlow~\cite{liu2026iamflow} & 4 & 0.339 & 0.607 & 0.588 & 19.9 & 37.6 & 20.7 & 69.0 & 69.5 & 0.813 & 0.928 & 28.0 & 0.544 \\
LongLive~\cite{yang2025longlive} & 4 & 0.387 & 0.636 & 0.601 & 26.1 & 57.9 & 25.0 & 74.6 & 75.4 & 0.814 & 0.928 & 28.1 & \textbf{0.555} \\
\method (Ours) & 4 & \textbf{0.542} & \textbf{0.730} & 0.607 & \textbf{44.3} & \textbf{66.0} & \textbf{42.2} & \textbf{87.3} & \textbf{87.9} & \textbf{0.822} & 0.942 & \textbf{28.3} & 0.551 \\
\bottomrule
\end{tabular*}

\end{table*}

\begin{table*}[t]
 \centering
 \caption{\textbf{Ablation of Reference Forcing variants on all 320 cases.} All variants share reference writing and clean recache.}
 \label{tab:ablation}
 \footnotesize
 \setlength{\tabcolsep}{2pt}
\begin{tabular*}{\textwidth}{@{\extracolsep{\fill}}lccccccccccc@{}}
\toprule
\multicolumn{4}{c}{\textbf{Reference Forcing variants}} & \multicolumn{3}{c}{Similarity $\uparrow$} & \multicolumn{5}{c}{Judge score (\%) $\uparrow$} \\
\cmidrule(lr){5-7}\cmidrule(l){8-12}
Variant & \shortstack{with Local\\Refine} & \shortstack{with Standard\\Memory} & \shortstack{with State-aware\\Memory} & DINO & Ref. GME & Text GME & Identity & Intro. & Hold & Motion & Count \\
\midrule
Recache only & $\times$ & $\times$ & $\times$ & 0.387 & 0.636 & 0.601 & 26.1 & 57.9 & 25.0 & 74.6 & 75.4 \\
+ standard memory & $\times$ & $\checkmark$ & $\times$ & 0.488 & 0.698 & 0.603 & 36.8 & 59.7 & 35.6 & 82.9 & 83.7 \\
+ local refine & $\checkmark$ & $\checkmark$ & $\times$ & 0.527 & 0.719 & 0.604 & 41.2 & 64.7 & 39.4 & 86.2 & 86.8 \\
\textbf{Full model} & $\checkmark$ & $\times$ & $\checkmark$ & \textbf{0.542} & \textbf{0.730} & \textbf{0.607} & \textbf{44.3} & \textbf{66.0} & \textbf{42.2} & \textbf{87.3} & \textbf{87.9} \\
\bottomrule
\end{tabular*}

\end{table*}

\vspace{-6pt}
\paragraph{Evaluation protocol.}
References and their associated prompts are revealed only at the scheduled interaction; future updates remain hidden and emitted frames cannot be revised. Each reference stays valid until the same object is updated again, regardless of edits to other objects. Temporal analyses use 0--2 s, 2--6 s, and $>6$ s windows from actual application, bounded by the relevant reference lifetime or prompt segment. Expected objects that leave the frame or disappear count as failures. Metric definitions, aggregation, and uncertainty estimates are detailed in the experimental setup and supplementary.

\section{Experiments}
\label{sec:experiments}
\newcommand{\RfDino}{0.542}
\newcommand{\RfGme}{0.730}
\newcommand{\RfDinoOverVace}{0.046}
\newcommand{\RfGmeOverVace}{0.031}
\newcommand{\RfTextGme}{0.607}
\newcommand{\VaceTextGme}{0.629}
\newcommand{\RfIntroOverVace}{11.1}
\newcommand{\RfHoldOverVace}{0.189}
\newcommand{\MemoryDinoGain}{0.101}
\newcommand{\MemoryGmeGain}{0.062}
\newcommand{\LocalDinoGain}{0.039}
\newcommand{\LocalGmeGain}{0.021}
\newcommand{\LocalIntroGain}{5.05}
\newcommand{\VersionDinoGain}{0.015}
\newcommand{\VersionGmeGain}{0.011}
\newcommand{\VersionHoldGain}{2.87}
\newcommand{\MemoryEarly}{0.620}
\newcommand{\MemoryLate}{0.460}
\newcommand{\MemoryOther}{0.458}
\newcommand{\LocalEarly}{0.648}
\newcommand{\LocalLate}{0.502}
\newcommand{\LocalOther}{0.500}
\newcommand{\FullEarly}{0.647}
\newcommand{\FullLate}{0.522}
\newcommand{\FullOther}{0.530}

\newcommand{\DetailActionOff}{80.0}
\newcommand{\DetailActionOn}{83.9}
\newcommand{\DetailSwitchOff}{83.8}
\newcommand{\DetailSwitchOn}{89.1}
\newcommand{\DetailRefGmeOff}{0.773}
\newcommand{\DetailRefGmeOn}{0.782}
\newcommand{\DetailActionEarlyGain}{3.72}
\newcommand{\DetailActionMiddleGain}{4.43}
\newcommand{\DetailActionLateGain}{4.34}
\newcommand{\DetailAMTDeltaPP}{-0.027}
\newcommand{\DetailRoundFourOff}{0.416}
\newcommand{\DetailRoundFourOn}{0.517}
\newcommand{\DetailOtherOff}{0.415}
\newcommand{\DetailOtherOn}{0.516}
\newcommand{\DetailOtherIdentityOff}{21.4}
\newcommand{\DetailOtherIdentityOn}{37.0}
\newcommand{\DetailMemoryGmeOff}{0.666}
\newcommand{\DetailMemoryGmeOn}{0.721}
\newcommand{\DetailHoldOff}{15.7}
\newcommand{\DetailHoldOn}{33.2}
\newcommand{\DetailAMTCount}{160}
\newcommand{\DetailAMTScope}{all 160 high-motion cases}
\newcommand{\DetailMotionScope}{motion uses all 160 high-motion cases and their 60 motion-switch cases}

\subsection{Experimental Setup}
\vspace{6pt}
\paragraph{Benchmark and evaluation protocol.}
We evaluate all 320 scripts in \mbox{ReferenceStreaming320} using seed 1. At each interaction, all methods receive the same scripted inputs and continue from their own generated prefixes, following the online evaluation protocol in Sec.~\ref{sec:benchmark}.

\vspace{-12pt}
\paragraph{Implementation.}
All methods in Table~\ref{tab:main} use released Wan2.1-based 1.3B video backbones~\cite{wan2025}. Videos are generated at $832\times480$ resolution and 16 fps. The LongLive control, Reference Forcing, and MemFlow/IAMFlow adapters use LongLive's four-step sampling schedule~\cite{yang2025longlive}; Phantom and VACE use 50 steps.

Reference Forcing uses a frozen 16-step FLUX.3 Image Klein editor~\cite{bfl2026flux3}. Each chunk contains three temporal latent positions. At each edit, we replace the final latent position of the retained two-chunk history and recompute the KV cache for both chunks. The supplementary details RGB encoding, memory, masking, and conditioning configurations.

\vspace{-12pt}
\paragraph{Metrics.}
DINOv2~\cite{oquab2023dinov2} and Ref. GME~\cite{zhang2024gme} compare generated object regions with each object's currently valid reference image; Text GME measures alignment with the active video prompt. Qwen2.5-VL~\cite{bai2025qwen} scores \emph{Identity} (reference identity match), \emph{Intro.} (successful adoption of the new reference, for introductions and replacements), \emph{Hold} (appearance retention), \emph{Motion} (motion-instruction adherence), and \emph{Count} (subject-count correctness). We also report Quality, aggregating five normalized VBench dimensions~\cite{huang2024vbench}, segmented Consistency and CLIPScore~\cite{radford2021clip}, and global Aesthetic. Definitions, judge rules, and segment breakdowns appear in the supplementary. We weight each script equally.

\vspace{6pt}
\subsection{Comparison with Existing Methods}
\paragraph{Compared methods.}
Table~\ref{tab:main} separates bidirectional models from autoregressive streaming models. Phantom~\cite{liu2025phantom} and VACE~\cite{jiang2025vace} use sequential clips conditioned on their own final frames. Phantom also receives all valid references at each continuation. VACE masks the target at an interaction and uses the new reference only for that continuation; later clips receive no reference. Both use 50 steps versus four per streaming chunk.

MemFlow~\cite{ji2025memflow} and IAMFlow~\cite{liu2026iamflow} retain their memory mechanisms with our common editing/recache interface. MemFlow enables sparse memory attention. IAMFlow extends extraction and matching to all object categories without ground-truth identities. \emph{LongLive} uses the same editor and recache with only global/local context, a reference-aware control rather than the original prompt-only model.

\begin{figure*}[!t]
 \centering
 \includegraphics[width=\textwidth]{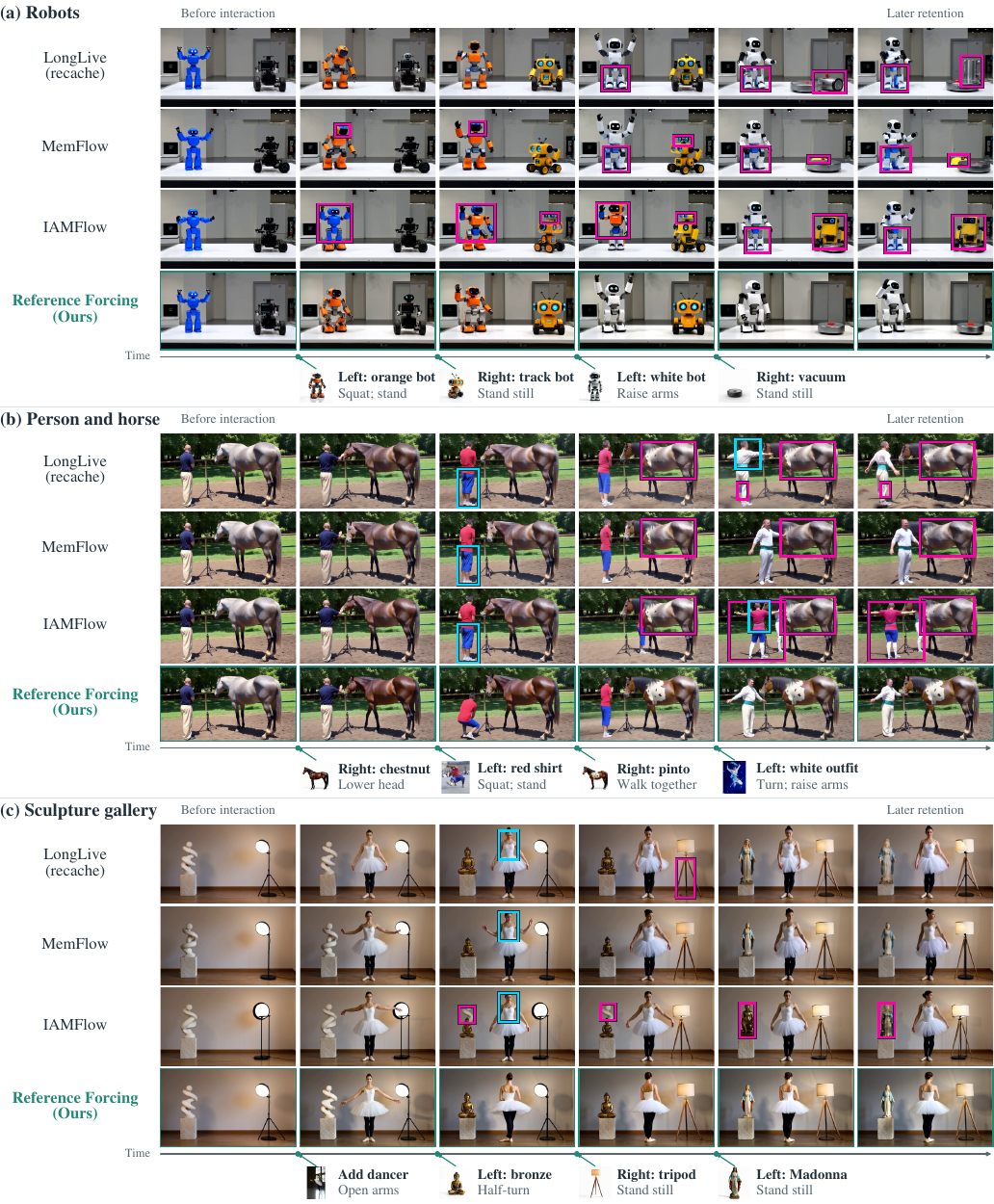}
 \caption{\textbf{Qualitative multi-round reference updates.} LongLive is the reference-recache baseline. \textcolor[HTML]{C40082}{Magenta boxes} highlight reference misalignment; \textcolor[HTML]{007D96}{cyan boxes} highlight motion misalignment.}
 \label{fig:story_comparison}
\end{figure*}

\vspace{-11pt}
\paragraph{Reference introduction and persistence.}
\method has the highest mean DINO (\RfDino{}), reference GME (\RfGme{}), and five judge scores. Against VACE, introduction improves by \RfIntroOverVace{} points, while Hold is nearly tied (+\RfHoldOverVace{} points). VACE leads Text GME (\VaceTextGme{} vs.\ \RfTextGme{}). Lower MemFlow/IAMFlow scores concern these reference-update adapters, not their original tasks.

\vspace{-12pt}
\paragraph{Qualitative Comparisons.}
Figure~\ref{fig:story_comparison} presents qualitative comparisons of multi-round reference updates.

\subsection{Ablation Study}
\begin{figure}[!t]
 \centering
 \includegraphics[width=\linewidth]{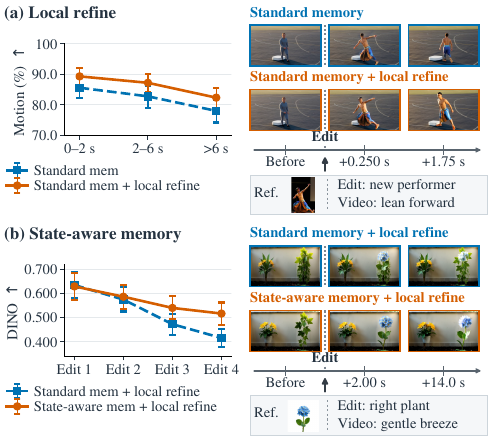}
 \caption{\textbf{Fine-grained ablations and interaction schematics.} Curves show (a) motion adherence over 160 high-motion cases and (b) valid-object DINO over 80 alternating cases.}
 \label{fig:ablation_detail}
 \vspace{-6pt}
\end{figure}

\paragraph{Progressive configurations.}
\emph{Standard Memory} reads all reference sinks in memory uniformly. \emph{Local Refine} weights local and stored-chunk reads by the changed-region prior. \emph{State-aware Memory} suppresses superseded object versions. Capacity, eviction, and global reads are fixed for the latter two additions.

\vspace{-16pt}
\paragraph{Complementary gains from the two read rules.}
At fixed memory capacity, local refine adds \LocalDinoGain{} DINO and \LocalGmeGain{} reference GME; version suppression adds \VersionDinoGain{} and \VersionGmeGain{}, respectively. Both read rules improve all eight aggregate means (\tabref{tab:ablation}).

\pagebreak
\paragraph{Local refine: reference retention and motion adherence.}
Table~\ref{tab:local_detail} tests two goals at fixed standard memory. For reference retention, local refine raises early DINO from \MemoryEarly{} to \LocalEarly{} and reference GME from \DetailRefGmeOff{} to \DetailRefGmeOn{}. For motion adherence, it raises the high-motion score from \DetailActionOff{}\% to \DetailActionOn{}\%; the motion-switch subset improves from \DetailSwitchOff{}\% to \DetailSwitchOn{}\%. Figure~\ref{fig:ablation_detail}(a) separates the temporal response: gains are \DetailActionEarlyGain{}, \DetailActionMiddleGain{}, and \DetailActionLateGain{} percentage points at 0--2 seconds, 2--6 seconds, and later. These results support better agreement with current motion instructions alongside reference retention.

\begin{table}[H]
 \centering
 \caption{\textbf{Local refine: reference retention and motion adherence.} Standard memory is fixed. Ref. DINO/GME cover the first two seconds of each reference lifetime over 320 cases. Motion covers full post-edit segments: all 160 high-motion cases and their 60 motion-switch cases.}
 \label{tab:local_detail}
 \footnotesize
 \setlength{\tabcolsep}{2pt}
 \begin{tabular}{@{}ccccc@{}}
\toprule
 & \multicolumn{2}{c}{Reference retention} & \multicolumn{2}{c}{Motion adherence (\%)} \\
\cmidrule(lr){2-3}\cmidrule(l){4-5}
Local refine & Ref. DINO $\uparrow$ & Ref. GME $\uparrow$ & High motion $\uparrow$ & Motion switch $\uparrow$ \\
\midrule
Off & 0.620\phantom{\textsubscript{\textcolor{rfteal}{+0.028}}} & 0.773\phantom{\textsubscript{\textcolor{rfteal}{+0.009}}} & 80.0\phantom{\textsubscript{\textcolor{rfteal}{+3.89}}} & 83.8\phantom{\textsubscript{\textcolor{rfteal}{+5.35}}} \\
On & 0.648\textsubscript{\textcolor{rfteal}{+0.028}} & 0.782\textsubscript{\textcolor{rfteal}{+0.009}} & 83.9\textsubscript{\textcolor{rfteal}{+3.89}} & 89.1\textsubscript{\textcolor{rfteal}{+5.35}} \\
\bottomrule
\end{tabular}

\end{table}

\vspace{-18pt}
\paragraph{Memory: retention after repeated updates.}
Table~\ref{tab:memory_detail} tests whether objects retain their valid reference states after other objects are updated. With local refine and three-chunk capacity fixed, state-aware memory raises unchanged-object DINO from \DetailOtherOff{} to \DetailOtherOn{} and identity matching from \DetailOtherIdentityOff{}\% to \DetailOtherIdentityOn{}\%. Across all valid objects, joint Hold rises from \DetailHoldOff{}\% to \DetailHoldOn{}\%. Figure~\ref{fig:ablation_detail}(b) complements this comparison with the four-round DINO trajectory: round-four scores improve from \DetailRoundFourOff{} to \DetailRoundFourOn{}. The image comparison illustrates preservation of the left flower while the right plant is updated. Together, these results support preserving still-valid objects across repeated edits while limiting interference from superseded states.

\begin{table}[H]
 \centering
 \caption{\textbf{Object retention after repeated updates.} Local refine and memory capacity are fixed. Scores average rounds 3--4 within each of 80 alternating-replacement cases. Ref. DINO and Identity Match are computed for objects not updated in that round; Hold covers all valid objects.}
 \label{tab:memory_detail}
 \footnotesize
 \setlength{\tabcolsep}{3pt}
 \begin{tabular}{@{}cccc@{}}
\toprule
Memory & Ref. DINO $\uparrow$ & Identity Match (\%) $\uparrow$ & All-object Hold (\%) $\uparrow$ \\
\midrule
Standard & 0.415\phantom{\textsubscript{\textcolor{rfteal}{+0.101}}} & 21.4\phantom{\textsubscript{\textcolor{rfteal}{+15.6}}} & 15.7\phantom{\textsubscript{\textcolor{rfteal}{+17.5}}} \\
State-aware & 0.516\textsubscript{\textcolor{rfteal}{+0.101}} & 37.0\textsubscript{\textcolor{rfteal}{+15.6}} & 33.2\textsubscript{\textcolor{rfteal}{+17.5}} \\
\bottomrule
\end{tabular}

\end{table}

\subsection{Memory Reading Strategies}
\label{sec:memory_strategies}
We compare uniform reads, temporal decay, whole-chunk suppression, and our object-version suppression at the same memory capacity, with local refine and reference recache fixed. Our policy achieves the highest scores on all three metrics, supporting the effectiveness of our memory reading strategy.

\begin{table}[H]
 \centering
 \caption{\textbf{Memory read policies comparison.} All-object: DINO similarity to current references; Unchanged: only objects not updated this round; New--old: current minus superseded reference similarity.}
 \label{tab:memory_strategies}
 \footnotesize
 \setlength{\tabcolsep}{2.5pt}
\begin{tabular}{@{}lccc@{}}
\toprule
Read policy & \shortstack{All-object\\DINO $\uparrow$} & \shortstack{Unchanged\\DINO $\uparrow$} & \shortstack{New--old\\DINO $\uparrow$} \\
\midrule
Uniform & 0.531 & 0.516 & 0.318 \\
Temporal decay & 0.603 & 0.597 & 0.475 \\
Whole-chunk suppression & 0.587 & 0.566 & 0.493 \\
Object-version suppression & \textbf{0.646} & \textbf{0.651} & \textbf{0.532} \\
\bottomrule
\end{tabular}

\end{table}

\section{Conclusion}
We presented \method for multi-round reference guided streaming video generation. Reference recache introduces visual references into streaming generation, while local refine reduces interference from outdated local conditions. State-aware reference memory retains still-valid object evidence and suppresses superseded versions. On \mbox{ReferenceStreaming320}, \method achieves the highest mean reference fidelity, interaction-success scores, and Quality among the compared methods. Formal ablations show complementary benefits: local refine improves early reference retention and motion-instruction adherence, while state-aware memory improves the identity preservation of objects not updated in the current round and joint holding after repeated updates. These results support adapting both local context and persistent memory to the current reference and motion instructions.

\clearpage
\section*{LLM Usage Statement}
We used OpenAI Codex to assist with code development and review, preparation of experiment scripts, and extraction of measurements from completed runs. Codex also assisted with literature searches, manuscript drafting and revision, and writing scripts for figure layout and document checks. Our experiments used Wan2.1-based models for video generation, FLUX.3 Image Klein for reference-guided image editing, and Qwen2.5-VL for automated scoring. The authors conceived the research idea and take responsibility for the manuscript and the reported results.

{\small
\bibliographystyle{ieeenat_fullname}
\bibliography{references}

@article{kong2024hunyuan,
  title={{HunyuanVideo}: A Systematic Framework for Large Video Generative Models},
  author={Kong, Weijie and Tian, Qi and Zhang, Zijian and Min, Rox and Dai, Zuozhuo and others},
  journal={arXiv preprint arXiv:2412.03603},
  year={2024},
  url={https://arxiv.org/abs/2412.03603}
}

@article{wan2025,
  title={{Wan}: Open and Advanced Large-Scale Video Generative Models},
  author={{Wan Team}},
  journal={arXiv preprint arXiv:2503.20314},
  year={2025},
  url={https://arxiv.org/abs/2503.20314}
}

@article{chen2024diffusionforcing,
  title={Diffusion Forcing: Next-token Prediction Meets Full-Sequence Diffusion},
  author={Chen, Boyuan and Mart{\'i} Mons{\'o}, Diego and Du, Yilun and Simchowitz, Max and Tedrake, Russ and Sitzmann, Vincent},
  journal={Advances in Neural Information Processing Systems},
  year={2024},
  url={https://arxiv.org/abs/2407.01392}
}

@article{huang2025selfforcing,
  title={Self Forcing: Bridging the Train-Test Gap in Autoregressive Video Diffusion},
  author={Huang, Xun and Li, Zhengqi and He, Guande and Zhou, Mingyuan and Shechtman, Eli},
  journal={Advances in Neural Information Processing Systems},
  year={2025},
  url={https://arxiv.org/abs/2506.08009}
}

@article{yang2025longlive,
  title={{LongLive}: Real-time Interactive Long Video Generation},
  author={Yang, Shuai and Huang, Wei and Chu, Ruihang and Xiao, Yicheng and Zhao, Yuyang and Wang, Xianbang and Li, Muyang and Xie, Enze and Chen, Yingcong and Lu, Yao and Han, Song and Chen, Yukang},
  journal={arXiv preprint arXiv:2509.22622},
  year={2025},
  url={https://arxiv.org/abs/2509.22622}
}

@article{zhu2026causalforcing,
  title={Causal Forcing: Autoregressive Diffusion Distillation Done Right for High-Quality Real-Time Interactive Video Generation},
  author={Zhu, Hongzhou and Zhao, Min and He, Guande and Su, Hang and Li, Chongxuan and Zhu, Jun},
  journal={arXiv preprint arXiv:2602.02214},
  year={2026},
  url={https://arxiv.org/abs/2602.02214}
}

@article{zhang2026vidus2,
  title={{Vidu S2}: Real-Time Interactive, Editable, and Spatial Video Generation},
  author={Zhang, Jintao and Jiang, Kai and Chen, Jintao and Wang, Xu and Liu, Deyuan and Li, Jungang and Chen, Dechuang and Lin, Ming and Zhou, Jingjiang and Jin, Haopeng and others},
  journal={arXiv preprint arXiv:2609.11638},
  year={2026},
  url={https://arxiv.org/abs/2609.11638}
}

@article{ok2026customforcing,
  title={Custom Forcing: Training-Free Subject Customization for Autoregressive Video Generation},
  author={Ok, Yunseung and Kim, Hyunsoo and Kim, Minseo and Kim, Suhyun},
  journal={arXiv preprint arXiv:2610.02914},
  year={2026},
  url={https://arxiv.org/abs/2610.02914}
}

@article{xu2026referstream,
  title={{ReferStream}: Interactive Subject Injection for Streaming Video Generation},
  author={Xu, Shuolin and Li, Guanyuan and Li, Boyu and Yao, Kelu and Xu, Xiaogang and Yu, Hongchuan and Yan, Shuicheng and Hu, Xiaobin},
  journal={arXiv preprint arXiv:2610.37566},
  year={2026},
  url={https://arxiv.org/abs/2610.37566}
}

@article{oquab2023dinov2,
  title={{DINOv2}: Learning Robust Visual Features without Supervision},
  author={Oquab, Maxime and Darcet, Timoth{\'e}e and Moutakanni, Th{\'e}o and Vo, Huy and Szafraniec, Marc and others},
  journal={arXiv preprint arXiv:2304.07193},
  year={2023},
  url={https://arxiv.org/abs/2304.07193}
}

@article{ravi2024sam2,
  title={{SAM 2}: Segment Anything in Images and Videos},
  author={Ravi, Nikhila and Gabeur, Valentin and Hu, Yuan-Ting and Hu, Ronghang and Ryali, Chaitanya and others},
  journal={arXiv preprint arXiv:2408.00714},
  year={2024},
  url={https://arxiv.org/abs/2408.00714}
}

@article{karaev2024cotracker3,
  title={{CoTracker3}: Simpler and Better Point Tracking by Pseudo-Labelling Real Videos},
  author={Karaev, Nikita and Makarov, Iurii and Wang, Jianyuan and Neverova, Natalia and Vedaldi, Andrea and Rupprecht, Christian},
  journal={arXiv preprint arXiv:2410.11831},
  year={2024},
  url={https://arxiv.org/abs/2410.11831}
}

@misc{bfl2026flux3,
  title={{FLUX.3 Image Klein}},
  author={{Black Forest Labs}},
  year={2026},
  howpublished={Official model card},
  url={https://huggingface.co/black-forest-labs/flux-3-image-klein}
}

@article{ji2025memflow,
  title={MemFlow: Flowing Adaptive Memory for Consistent and Efficient Long Video Narratives},
  author={Ji, Sihui and Chen, Xi and Yang, Shuai and Tao, Xin and Wan, Pengfei and Zhao, Hengshuang},
  journal={arXiv preprint arXiv:2512.14699}, year={2025},
  url={https://arxiv.org/abs/2512.14699}
}

@article{liu2026iamflow,
  title={Advancing Narrative Long Video Generation via Training-Free Identity-Aware Memory},
  author={Liu, Jinzhuo and Zhang, Jiangning and Jiang, Wencan and Wang, Yabiao and Liang, Dingkang and Xue, Zhucun and Yi, Ran and Liu, Yong},
  journal={arXiv preprint arXiv:2605.18733}, year={2026},
  url={https://arxiv.org/abs/2605.18733}
}

@article{zhang2024gme,
  title={GME: Improving Universal Multimodal Retrieval by Multimodal LLMs},
  author={Zhang, Xin and Zhang, Yanzhao and Xie, Wen and Li, Mingxin and Dai, Ziqi and Long, Dingkun and Xie, Pengjun and Zhang, Meishan and Li, Wenjie and Zhang, Min},
  journal={arXiv preprint arXiv:2412.16855}, year={2024},
  url={https://arxiv.org/abs/2412.16855}
}

@article{bai2025qwen,
  title={Qwen2.5-VL Technical Report},
  author={Bai, Shuai and Chen, Keqin and Liu, Xuejing and Wang, Jialin and Ge, Wenbin and Song, Sibo and others},
  journal={arXiv preprint arXiv:2502.13923}, year={2025},
  url={https://arxiv.org/abs/2502.13923}
}

@article{liu2025phantom,
  title={Phantom: Subject-Consistent Video Generation via Cross-Modal Alignment},
  author={Liu, Lijie and Ma, Tianxiang and Li, Bingchuan and Chen, Zhuowei and Liu, Jiawei and Li, Gen and Zhou, Siyu and He, Qian and Wu, Xinglong},
  journal={arXiv preprint arXiv:2502.11079},
  year={2025},
  url={https://arxiv.org/abs/2502.11079}
}

@inproceedings{jiang2025vace,
  title={VACE: All-in-One Video Creation and Editing},
  author={Jiang, Zeyinzi and Han, Zhen and Mao, Chaojie and Zhang, Jingfeng and Pan, Yulin and Liu, Yu},
  booktitle={Proceedings of the IEEE/CVF International Conference on Computer Vision},
  pages={17191--17202},
  year={2025},
  url={https://arxiv.org/abs/2503.07598}
}

@inproceedings{huang2024vbench,
  title={{VBench}: Comprehensive Benchmark Suite for Video Generative Models},
  author={Huang, Ziqi and He, Yinan and Yu, Jiashuo and Zhang, Fan and Si, Chenyang and Jiang, Yuming and Zhang, Yuanhan and Wu, Tianxing and Jin, Qingyang and Chanpaisit, Nattapol and Wang, Yaohui and Chen, Xinyuan and Wang, Limin and Lin, Dahua and Qiao, Yu and Liu, Ziwei},
  booktitle={Proceedings of the IEEE/CVF Conference on Computer Vision and Pattern Recognition},
  year={2024}, url={https://arxiv.org/abs/2311.17982}
}

@inproceedings{radford2021clip,
  title={Learning Transferable Visual Models From Natural Language Supervision},
  author={Radford, Alec and Kim, Jong Wook and Hallacy, Chris and Ramesh, Aditya and Goh, Gabriel and Agarwal, Sandhini and Sastry, Girish and Askell, Amanda and Mishkin, Pamela and Clark, Jack and Krueger, Gretchen and Sutskever, Ilya},
  booktitle={Proceedings of the International Conference on Machine Learning},
  pages={8748--8763}, year={2021}, url={https://proceedings.mlr.press/v139/radford21a.html}
}

@inproceedings{ICLR2026_935151cc,
 author = {Liu, Kunhao and Hu, Wenbo and Xu, Jiale and Shan, Ying and Lu, Shijian},
 booktitle = {International Conference on Learning Representations},
 editor = {C. Vondrick and B. Hariharan and C. Raffel and L. Pinto and D. Yang and A. Faust},
 pages = {91177--91196},
 title = {{Rolling Forcing: Autoregressive Long Video Diffusion in Real Time}},
 url = {https://proceedings.iclr.cc/paper_files/paper/2026/file/935151cc6cb5d8b6816133b75233775a-Paper-Conference.pdf},
 volume = {2026},
 year = {2026}
}

@InProceedings{Yin_2025_CVPR,
    author    = {Yin, Tianwei and Zhang, Qiang and Zhang, Richard and Freeman, William T. and Durand, Fredo and Shechtman, Eli and Huang, Xun},
    title     = {{From Slow Bidirectional to Fast Autoregressive Video Diffusion Models}},
    booktitle = {Proceedings of the IEEE/CVF Conference on Computer Vision and Pattern Recognition (CVPR)},
    month     = {June},
    year      = {2025},
    pages     = {22963-22974}
}

@InProceedings{Henschel_2025_CVPR,
    author    = {Henschel, Roberto and Khachatryan, Levon and Poghosyan, Hayk and Hayrapetyan, Daniil and Tadevosyan, Vahram and Wang, Zhangyang and Navasardyan, Shant and Shi, Humphrey},
    title     = {{StreamingT2V: Consistent, Dynamic, and Extendable Long Video Generation from Text}},
    booktitle = {Proceedings of the IEEE/CVF Conference on Computer Vision and Pattern Recognition (CVPR)},
    month     = {June},
    year      = {2025},
    pages     = {2568-2577}
}

@misc{chen2025skyreelsv2infinitelengthfilmgenerative,
      title={{SkyReels-V2: Infinite-length Film Generative Model}},
      author={Guibin Chen and Dixuan Lin and Jiangping Yang and Chunze Lin and Junchen Zhu and Mingyuan Fan and Hao Zhang and Sheng Chen and Zheng Chen and Chengcheng Ma and Weiming Xiong and Wei Wang and Nuo Pang and Kang Kang and Zhiheng Xu and Yuzhe Jin and Yupeng Liang and Yubing Song and Peng Zhao and Boyuan Xu and Di Qiu and Debang Li and Zhengcong Fei and Yang Li and Yahui Zhou},
      year={2025},
      eprint={2504.13074},
      archivePrefix={arXiv},
      primaryClass={cs.CV},
      url={https://arxiv.org/abs/2504.13074},
}

@misc{ai2025magi1autoregressivevideogeneration,
      title={{MAGI-1: Autoregressive Video Generation at Scale}},
      author={{Sand.ai} and Hansi Teng and Hongyu Jia and Lei Sun and Lingzhi Li and Maolin Li and Mingqiu Tang and Shuai Han and Tianning Zhang and W. Q. Zhang and Weifeng Luo and Xiaoyang Kang and Yuchen Sun and Yue Cao and Yunpeng Huang and Yutong Lin and Yuxin Fang and Zewei Tao and Zheng Zhang and Zhongshu Wang and Zixun Liu and Dai Shi and Guoli Su and Hanwen Sun and Hong Pan and Jie Wang and Jiexin Sheng and Min Cui and Min Hu and Ming Yan and Shucheng Yin and Siran Zhang and Tingting Liu and Xianping Yin and Xiaoyu Yang and Xin Song and Xuan Hu and Yankai Zhang and Yuqiao Li},
      year={2025},
      eprint={2505.13211},
      archivePrefix={arXiv},
      primaryClass={cs.CV},
      url={https://arxiv.org/abs/2505.13211},
}

@inproceedings{ICLR2026_8a30aba6,
 author = {Cui, Jiaxing and Wu, Jie and Li, Ming and Yang, Tao and Li, Xiaojie and Wang, Rui and Bai, Andrew and Ban, Yuanhao and Hsieh, Cho-Jui},
 booktitle = {International Conference on Learning Representations},
 editor = {C. Vondrick and B. Hariharan and C. Raffel and L. Pinto and D. Yang and A. Faust},
 pages = {85802--85822},
 title = {{Self-Forcing++: Towards Minute-Scale High-Quality Video Generation}},
 url = {https://proceedings.iclr.cc/paper_files/paper/2026/file/8a30aba6514b56d02976f49797f6338a-Paper-Conference.pdf},
 volume = {2026},
 year = {2026}
}

@inproceedings{ICLR2026_0cece806,
 author = {Shin, Joonghyuk and Li, Zhengqi and Zhang, Richard and Zhu, Jun-Yan and Park, Jaesik and Shechtman, Eli and Huang, Xun},
 booktitle = {International Conference on Learning Representations},
 editor = {C. Vondrick and B. Hariharan and C. Raffel and L. Pinto and D. Yang and A. Faust},
 pages = {7381--7406},
 title = {{MotionStream: Real-Time Video Generation with Interactive Motion Controls}},
 url = {https://proceedings.iclr.cc/paper_files/paper/2026/file/0cece806cd3d1dfad4a893f016ad3d7d-Paper-Conference.pdf},
 volume = {2026},
 year = {2026}
}

@InProceedings{Tan_2025_ICCV,
  author = {Tan, Zhenxiong and Liu, Songhua and Yang, Xingyi and Xue, Qiaochu and Wang, Xinchao},
  title = {{OminiControl}: Minimal and Universal Control for Diffusion Transformer},
  booktitle = {Proceedings of the IEEE/CVF International Conference on Computer Vision (ICCV)},
  month = {October},
  year = {2025},
  pages = {14940--14950}
}

@InProceedings{Ju_2023_CVPR,
  author = {Ju, Xuan and Zeng, Ailing and Wang, Jianan and Xu, Qiang and Zhang, Lei},
  title = {{Human-Art}: A Versatile Human-Centric Dataset Bridging Natural and Artificial Scenes},
  booktitle = {Proceedings of the IEEE/CVF Conference on Computer Vision and Pattern Recognition (CVPR)},
  month = {June},
  year = {2023},
  pages = {618--629}
}

@InProceedings{lin2014coco,
  author = {Lin, Tsung-Yi and Maire, Michael and Belongie, Serge and Hays, James and Perona, Pietro and Ramanan, Deva and Doll{\'a}r, Piotr and Zitnick, C. Lawrence},
  title = {Microsoft {COCO}: Common Objects in Context},
  booktitle = {Computer Vision -- ECCV 2014},
  year = {2014},
  pages = {740--755},
  publisher = {Springer International Publishing},
  doi = {10.1007/978-3-319-10602-1_48}
}

@InProceedings{deng2009imagenet,
  author = {Deng, Jia and Dong, Wei and Socher, Richard and Li, Li-Jia and Li, Kai and Fei-Fei, Li},
  title = {{ImageNet}: A Large-Scale Hierarchical Image Database},
  booktitle = {2009 IEEE Conference on Computer Vision and Pattern Recognition},
  year = {2009},
  month = {June},
  pages = {248--255},
  publisher = {IEEE},
  doi = {10.1109/CVPR.2009.5206848}
}
}
\end{document}